\documentclass[
sigconf,
]{acmart}

\usepackage[textsize=tiny]{todonotes}
\usepackage{subcaption}
\usepackage{enumerate}
\usepackage{layouts}
\usepackage{multirow}
\usepackage{graphicx}
\usepackage{xurl}

\copyrightyear{2027}
\acmYear{2027}
\setcopyright{cc}
\setcctype{by-nc-nd}
\acmConference[HRI '27] {Proceedings of the 2027 ACM/IEEE International Conference on Human-Robot Interaction}{March 8--12, 2027}{Santa Clara, CA, USA.}
\acmBooktitle{Proceedings of the 2027 ACM/IEEE International Conference on Human-Robot Interaction (HRI '27), March 8--12, 2027, Santa Clara, CA, USA}
\acmISBN{979-8-4007-2893-8/2027/03}
\acmDOI{3833868.3874447}

\begin{document}

\title{Human-Robot Collaboration Performance and Failure Taxonomy in Generative Visuomotor Models}

\author{Amanuel Ergogo}
\affiliation{%
  \department[0]{RARE Lab}
  \institution{University of South Florida}
  \city{Tampa}
  \state{Florida}
  \country{USA}
}
\email{aergogo@usf.edu}
\orcid{0009-0001-8333-799X}

\author{Grant Henderson}
\affiliation{%
  \department[0]{RARE Lab}
  \institution{University of South Florida}
  \city{Tampa}
  \state{Florida}
  \country{USA}
}
\email{granthenderson@usf.edu}
\orcid{0009-0004-4668-1996}

\author{Miguel Mateo Osorio Vela}
\affiliation{%
  \department[0]{RARE Lab}
  \institution{University of South Florida}
  \city{Tampa}
  \state{Florida}
  \country{USA}
}
\email{mmosoriovela@usf.edu}
\orcid{0009-0003-7321-750X}

\author{Vidhi Mudaliar}
\affiliation{%
  \department[0]{RARE Lab}
  \institution{University of South Florida}
  \city{Tampa}
  \state{Florida}
  \country{USA}
}
\email{vidhim@usf.edu}
\orcid{0009-0008-5687-044X}

\author{Zhao Han}
\affiliation{%
  \department[0]{RARE Lab}
  \institution{University of South Florida}
  \city{Tampa}
  \state{Florida}
  \country{USA}
}
\email{zhaohan@usf.edu}
\orcid{0000-0002-8243-7411}

\begin{abstract}
Generative visuomotor policies, such as the Action Chunking Transformer (ACT) and Diffusion Policy, are commonly evaluated for autonomous solo manipulation skills, leaving their collaborative capabilities less understood.
To assess their collaborative performance, we conducted a within-subjects study ($N=32$) in a representative medication-dispensing collaborative kitting task, in which participants collaborated with either a human partner, a robot controlled by ACT, or a Diffusion Policy to fulfill a prescription.
Leveraging a mixed-methods quantitative and qualitative analysis, we measured effectiveness, efficiency, as well as safety, and, through video analysis, we also derived a taxonomy of collaboration failures.
Regarding collaboration effectiveness, results revealed that ACT and Diffusion have reduced collaboration task success: 81\% for Human-ACT and 75\% for Human-Diffusion, compared to nearly perfect success for Human-Human at 99\%. For collaboration efficiency, we found robot partners (ACT: 16.6s; Diffusion: 19s) were faster than Human-Human (23.3s), and a follow-up video analysis attributes this largely to communication time that helps effectively complete the collaboration. 
Identifying 95 collaboration failures through a qualitative video analysis by four independent coders, we categorized them into six categories: passive waiting, redundant retrieval, capability miscalibration, task model uncertainty, safety avoidance, and safety conflict. With these results, we suggest three potential design priorities for the human-robot interaction and human-centered robot learning communities to
inform improvement of the collaboration performance of generative visuomotor policies: clarification of intent to reduce waiting and redundant retrieval, capability and uncertainty calibration to help humans form an accurate mental model and prevent task slowdown, and interruptible replanning to mitigate safety-critical failures.
\textbf{Project page: \url{https://robot-learning-failure-analysis.therarelab.com/}}.
\end{abstract}


\begin{teaserfigure}
    \centering
    \includegraphics{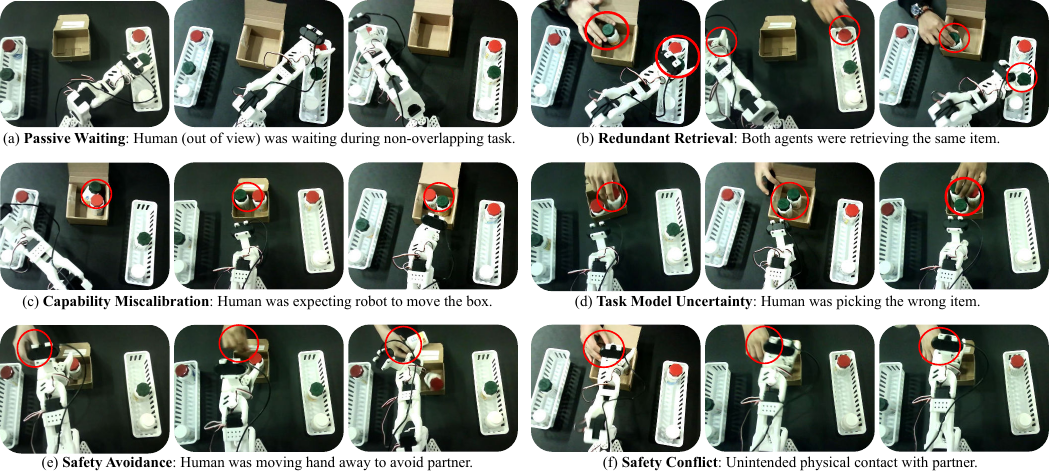}
    \caption{To assess the collaboration performance of state-of-the-art generative visuomotor models, which are often evaluated in solo manipulation, we conducted a human-subjects study and a failure analysis, contributing empirical evidence and a taxonomy. This figure shows key frames from videos for representative examples of the six collaboration failures in the taxonomy. To browse all videos, please visit \url{https://huggingface.co/spaces/therarelab/hrc-failures}.}
    \Description{Six labeled panels, (a) through (f), each a short sequence of overhead video key frames from the workstation, with red circles highlighting the hands or objects involved in the failure. (a) Passive Waiting: the robot acts while the human out of frame waits. (b) Redundant Retrieval: a human hand and the robot reach for the same bottle. (c) Capability Miscalibration: the human waits by the patient box for a robot action that does not come. (d) Task Model Uncertainty: the human reaches for a bottle the robot has already taken. (e) Safety Avoidance: the human withdraws a hand as the robot approaches. (f) Safety Conflict: a human hand and the robot make near contact.}
    \label{fig:failures}
\end{teaserfigure}

\maketitle

\section{Introduction}
\label{sec:introduction}

Robots are increasingly deployed in human environments, where success depends not only on autonomous task performance but also on the ability to collaborate with people~\cite{Ajoudani2018SurveyHRC, Goodrich2008HumanRobot}. 
In domains like healthcare, logistics, and manufacturing, effective collaboration requires shared understanding
and adaptive behavior~\cite{Ajoudani2018SurveyHRC, Li2023ProactiveHRC}. 
When collaboration breaks down, it can compromise overall collaboration outcomes like task success and efficiency, as well as reduce the safety of human partners, which
ultimately hindering the adoption of robotic systems in human-robot collaboration \cite{Berx2022SafetyReadiness}.

This challenge is becoming urgent with the increasing adoption of generative robot policies such as  Action Chunking Transformer (ACT) \cite{zhao2023-act} and diffusion policies \cite{chi2023diffusion} as well as ACT- and diffusion-powered foundation models~\cite{bjorck2025groot, Brohan2023RT2, Zhang2024FoundationSurvey} and world 
models~\cite{ye2026world, yuan2603fastworld, wang2026world} for robotics.
Yet,
%
our understanding of these policies' successes and failures during collaborative tasks remains limited~\cite{Honig2018FailureReview,kim2020contextualBanditHRC}, largely because existing evaluations focus on autonomous solo manipulation with little human collaboration~\cite{zhao2023-act, chi2023diffusion}. 

Moreover, compared with conventional robot behavior representations such as behavior trees~\cite{colledanchise2018behavior} and finite-state machines with explicit and traceable decision logic \cite{han2021building}, these generative policies model multimodal action distributions~\cite{chi2023diffusion}
and produce actions from latent representations without exposing human-interpretable reasoning at run time, which can make it difficult for a human collaborator (e.g., to anticipate the robot's next action) to collaborate effectively. 
Thus, along with the current solo-manipulation only evaluation, non-implicit representation further motivates us to investigate the human-robot collaboration performance of the state-of-the-art generative visuomotor models.

To address this gap, we conducted a human-subjects study ($N = 32$) to compare two widely-used state-of-the-art visuomotor policies, ACT and Diffusion Policy that also power the promising vision-language action (VLA) models (e.g., \cite{bjorck2025groot,team2024octo,wen2024tinyvla}), with human-human collaboration and analyzed collaboration failures. Specifically, it involves a medication-dispensing collaborative kitting task to fulfill a patient order by collecting medication bottles and placing them in a patient box. This task characterizes subtask allocation and task sequencing while working in a shared physical workspace, which makes results potentially applicable to many collaborative tasks.

%
With a mixed-methods quantitative and qualitative approach, we measured collaborative task-level metrics such as success, completion time, and safety, also
analyzed collaboration breakdowns through video coding
to develop a collaboration failure taxonomy.
This work evaluates generative visuomotor policies beyond autonomous manipulation with human–robot collaboration and provides a video-grounded taxonomy of collaboration failures together with a publicly available codebook and visualization at \url{https://huggingface.co/spaces/therarelab/hrc-failures}. With these findings, we provide human–robot collaboration and human-centered robot learning researchers with three potential design priorities for developing learned robot teammate capabilities besides autonomous solo manipulation.
%

In summary, our main \textbf{contributions}
are threefold:
\begin{enumerate}
\item Through a within-subjects study ($N=32$), 
we provide \textbf{empirical evidence on the generative visuomotor policies' performance during human-robot collaboration through a representative medication dispensing task} with common collaboration elements such as subtask allocation and task sequencing. We found ACT and Diffusion both have reduced task success but faster completion time. Follow-up analysis showed that human teams spent time communicating to ensure almost perfect task success.

\item Using grounded-theory video coding, we contribute a six-category \textbf{collaboration failure taxonomy} from 95 collaboration failures (Section \ref{sec:failure-analysis}): passive waiting, redundant retrieval, capability miscalibration, task model uncertainty, safety avoidance, and safety conflict. We also release a codebook visualization tool to support browsing failure categories and all video clips: \url{https://huggingface.co/spaces/therarelab/hrc-failures}.

\item Finally, tied to measurable failures categorized in our taxonomy, we present \textbf{three potential design priorities} (Section~\ref{sec:discussion}) 
to inform improvement of the collaboration capabilities of generative visuomotor policies:
\begin{enumerate}
    \item make model's intent legible to support robot's action anticipation, reduce passive waiting, and prevent redundant actions,
    \item communicate capabilities and uncertainty to support human expectation calibration to form a more accurate mental model of robots and prevent slowdown,
    \item and enable interruptible replanning to allow recovery when the human’s action changes the state distribution, thus mitigating safety-critical failures.
\end{enumerate}


\end{enumerate}


\section{Related Work}\label{sec:related}

\subsection{Generative Visuomotor Policies}

Generative visuomotor models combine generative modeling with visuomotor control, learning end-to-end visuomotor policies that condition action generation on visual observations~\cite{chi2023diffusion,zhao2023-act}. By modeling a distribution over actions or action sequences, they capture complex behaviors that are hard to represent with unimodal imitation learning objectives~\cite{chi2023diffusion}. 
%
They are also increasingly used in vision-language-action (VLA) architectures, as generative action decoders, where the choice of decoder (e.g., diffusion~\cite{bjorck2025groot,team2024octo,wen2024tinyvla}, flow matching~\cite{bjorck2025groot, shukor2025smolvla}, autoregressive~\cite{kim2024openvla,Brohan2023RT2}) determines how actions are generated from latent representations.
Among widely used end-to-end visuomotor controllers, ACT learns a conditional variational autoencoder (VAE) over variable-length action chunks~\cite{zhao2023-act}, whereas Diffusion Policy formulates action selection as conditional denoising in action space, iteratively refining a noisy action sample into a feasible trajectory given the current observation~\cite{chi2023diffusion}.

Unlike conventional robot behavior representations such as Behavior Trees (BTs) \cite{colledanchise2018behavior} and finite state machines, where state, transitions, and guards are explicit and traceable~\cite{han2021building}, and unlike supervised behavioral cloning models~\cite{mandlekar2022what} 
where post-hoc methods (e.g., feature attribution) can provide partial input-output explanations~\cite{lundberg2017shap}, ACT- and diffusion-based policies generate actions from latent representations without exposing human-interpretable decision logic. This makes them hard to understand to collaborators; for example, anticipating the robot’s next action can be difficult~\cite{sakai2021explainable,alonso2018sharedautonomy}.

On standard single-agent manipulation benchmarks, both ACT and diffusion policies achieve strong autonomous solo manipulation performance. ACT \cite{zhao2023-act} had a 95\% average success rate across six manipulation tasks (e.g., translucent cup opening, battery slotting, and zip-lock opening) using around 300 demonstrations. Diffusion Policy \cite{chi2023diffusion} was benchmarked on tasks spanning four suites, RoboMimic (Lift, Can, Square, Transport, Tool Hang), Push-T, Multimodal Block Pushing, and Franka Kitchen, and had a 46.9\% success rate improvement over prior imitation learning baselines: LSTM-GMM/BC-RNN \cite{mandlekar2022what} and Implicit Behavioral Cloning (IBC) \cite{florence2022implicit}.

However, the evaluations remain solely in autonomous solo manipulation settings with little human presence
\cite{zhao2023-act, chi2023diffusion, kim2024openvla, wen2024tinyvla}. Despite recent efforts toward collaborative robot learning \cite{xu2026learning}, it remains unclear how these policies perform during collaboration tasks
in shared workspaces with human teammates.
To address this gap, we examine ACT and Diffusion policies as robot teammates in a collaborative task, using matched training data and a human-subjects study to evaluate collaboration outcomes and characterize collaboration failures.

\subsection{Collaborative Robots and Its Failures}

Human-robot collaboration refers to humans and robots working together in a shared space to achieve common goals \cite{bauer2008human}. To work with humans, collaboration requires safe physical interaction~\cite{Haddadin2008Collision, Lasota2017SafeHRI}, calibrated trust and mutual adaptation~\cite{Nikolaidis2017MutualAdaptation, Nikolaidis2017SharedAutonomy}, and communication that supports predictability and legible intent~\cite{Villani2018IndustrialSurvey, Dragan2013Legibility}.
Human-robot collaboration systems also rely on planning and control methods that account for human motion and dynamic environments~\cite{Park2017IPlanner, LasotaShah2015HumanAwareMotionPlanning}. Recently, large language models (LLMs) are integrated for human-robot collaborative manipulation, e.g., MICoBot \cite{yu2026mixed} uses LLMs' language capabilities to enable task-directed dialog to find successful collaborative plans and strategies that minimize human effort.
Regarding collaboration failures, prior work has examined robot errors in speech-based assistive collaboration, showing that speech recognition errors, intent decoding errors, and execution failures can shape user communication patterns and perceptions during collaborative cooking tasks~\cite{kodur2025exploring}. However, such work treats errors mainly as system-level events rather than deriving a task-grounded taxonomy of collaboration failures for generative visuomotor robot teammates.
For collaboration breakdowns, prior studies 
use mainly \emph{a priori} error codes applied to user-study data reported in the literature. Notably, \citet{giuliani2015socialSignals} aggregated error situations across five HRI user studies and coded them as social norm violations or technical failures, then related them to human verbal and non-verbal signals. \citet{caterino2023hriEmpirical} studied human error in a VR-simulated aircraft-assembly task, comparing participants who performed the task in a shared workspace with a robot present against participants who performed the same task without a robot.

These approaches,
however, largely predate modern end-to-end visuomotor policies, thus leaving a gap in the collaboration breakdowns in current state-of-the-art robot learning advances.
In this work, we address this knowledge gap by evaluating the collaboration performance of state-of-the-art visuomotor policies, ACT~\cite{zhao2023-act} and Diffusion Policy~\cite{chi2023diffusion}.

\section{Hypotheses}\label{subsec:hypotheses}
As grounded in related work that the ACT and diffusion policies are often evaluated in autonomous solo manipulation and rarely consider collaborative contexts ~\cite{robot-dataset}, we believe they have lower collaboration performance and propose the following hypotheses.

\textbf {H1 -- Lower Effectiveness}. Visuomotor policies will underperform 
in human-robot collaborative tasks compared to human partners, measured by the percentage of completed collaborations.

\textbf{H2 -- Less Safe}. Visuomotor policies will have more safety violations than the human partner, measured by the rate of simultaneous and conflicting access to shared task space.

\textbf {H3 -- Lower Efficiency}. Visuomotor policies will take longer to complete tasks than human partners.

To better understand the results%
, we are also interested in \textbf{qualitatively examining different failures}, e.g., which specific collaboration failures drive these differences, and how failures affect effectiveness, safety, and efficiency.

\section{Experiment Design}\label{subsec:design}


To test the hypotheses, we designed a human-subjects study using a within-subjects design.
A Latin square counterbalanced the ordering effects
\cite{latinsquare_design}.
To facilitate reproducibility, we make all code, datasets, and models
available: \url{https://github.com/TheRARELab/robot-learning-failure-analysis}.

\subsection{Participants}

32 participants were recruited from the authors’
institution through flyers posted around campus. In a free-form response question on gender identity, 17 (53.125\%) identified as female and 15 (46.875\%) identified male and none reported any other gender identity. Participants' age ranges from 18 to 39 (\(M = 20.0\), \(SD = 4.6\)).
Regarding experience with robots,
64.3\% somewhat agree or higher, 17.9\% were neutral, and 17.9\% somewhat disagree or disagree.


\begin{figure}
    \centering
    \includegraphics[width=2in]{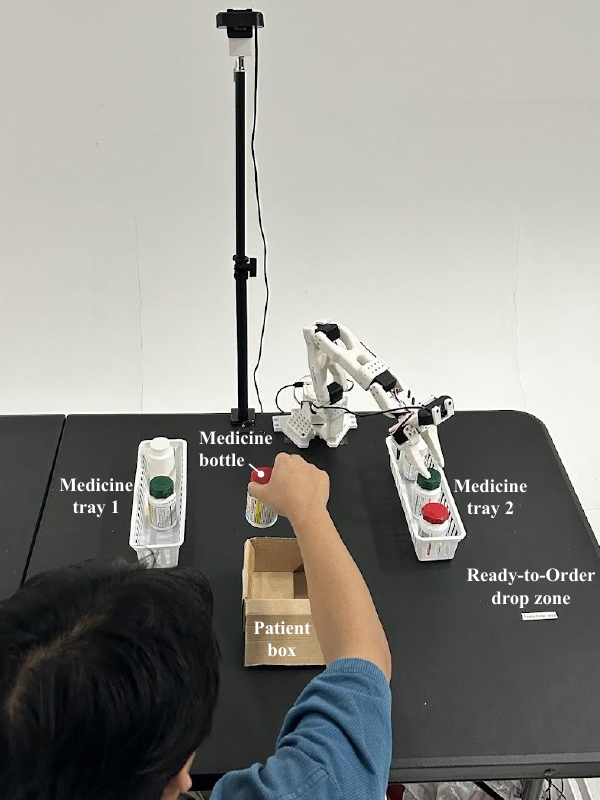}
    \caption{
    The collaborative medication-dispensing task setup:
    a robot arm, two medicine trays, and a patient box.}
    \Description{Photograph of the collaborative medication-dispensing workstation, viewed from behind a seated participant. At front center of a dark tabletop, a person places a bottle into a box; at center-back, a robot arm reaches for a bottle at the center-right medicine tray. Labeled elements, left to right: Medicine tray 1, a Patient box at front center, Medicine tray 2, and a Ready-to-Order drop zone at right. An overhead camera on a vertical stand points down at the workspace.}
    \label{fig:experimental setup}
\end{figure}

\subsection{Representative Collaboration Task} 
\label{subsec:task}

In the study, participants were tasked to finish a collaborative medication-dispensing task after announcing the patient's order. 
Specifically, a human and a robot were asked to retrieve medicine bottles based on the patient order from two medicine trays, place them in a patient box, then the human verified the contents, sealed the box, and transported it to the ready-to-order area.

This multi-task order fulfillment task belongs to the broad collaborative kitting tasks \cite{angleraud2021coordinating, han2020towards} where different parts were collected into complete kits, and involves common elements in collaborative tasks, such as coordinating actions in a shared physical workspace, subtask allocation (i.e., retrieval of bottles in different color), task sequencing (i.e., content verification and box sealing are after medication bottle retrieval). These collaboration elements make the task applicable to many other collaborative tasks such as assembly, order fulfillment, laboratory automation, and handover, 
where human and robot partners must coordinate subactions, infer intent, avoid redundant actions, and recover from unexpected partner behavior.


As shown in Figure \ref{fig:experimental setup}, the collaboration was done in a shared workstation with two medicine trays, a patient box, and a Ready-to-Order drop zone.
We used a 6-DoF SO-ARM 101 arm \cite{Knight_Standard_Open_SO-100} with a parallel gripper, positioned next to the participant, and ran either the ACT or Diffusion Policy. Overhead and wrist cameras captured the workspace for policy input and video coding. For safety, all participants have access to an emergency foot pedal \cite{foot_pedal}, placed below the table near participants' feet to stop the robot.

\subsection{Conditions and Model Training} \label{subsec:conditions}


  

As implied so far, there are three conditions where a human participant collaborated with a robot in three ways. 
%
In the \textbf{Human-ACT} and the \textbf{Human-Diffusion} condition, a participant collaborated with a robot controlled either by ACT or a Diffusion policy.
For baseline, we implemented a \textbf{Human-Human} condition in which the robot was controlled by another participant, just like how demonstrations were provided by teleoperating the robot arm with a leader robot arm. Participants practiced until they reported feeling comfortable with the teleoperation.
%

We trained both ACT and Diffusion on the same demonstration dataset, collected in the same task and environment. 
Specifically, we collected 602 demonstration episodes using a leader-follower~\cite{zhao2023-act} teleoperation setup, in which joint positions (proprioception) and camera streams (vision) were recorded while the follower mirrored the leader's motion.
Each demonstration consists of retrieving target bottles from containers, placing them in a box, verifying the order, and moving to the ready-order area collaboratively with a human. At each control time step \(t\), we record the robot arm joint positions \(q_t\), the gripper state, and RGB video from overhead (human-facing) and wrist-mounted cameras.

In total, the dataset comprises 602
demonstrations, totaling 216{,}874 frames recorded at 30\,fps. The dataset varies in bottle color, green or red, tray side, left or right, and the number of bottles retrieved (one or two) each task variation contains 50 episodes. While the dataset was collected without restrictions in order to capture natural collaboration patterns, we found it includes concurrent actions (e.g., the human retrieves the red bottle from the right container while the robot retrieves the green bottle from the left), sequential actions (e.g., the robot places an item in the box, then the human verifies and moves it to the ready-order area), and flexible role allocation (e.g., either partner may retrieve a bottle or place it in the box, but only the human verifies and delivers the box).

\begin{figure}
    \centering
    \includegraphics{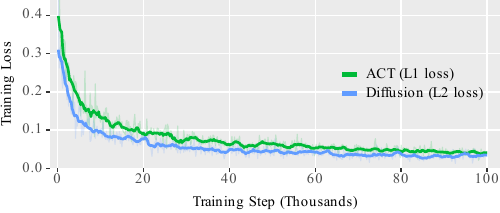}
    \caption{
    Training performance of the ACT and Diffusion policies over 100{,}000 iterations on the medication-dispensing dataset. Both models converge with stable loss, confirming effective policy learning.
    }
    \Description{Line graph of training loss over 100,000 iterations for the ACT and Diffusion policies. The horizontal axis is iterations from 0 to about 100,000; the vertical axis is loss from 0 to about 0.6. Both curves fall steeply during roughly the first 20,000 iterations, from about 0.5 to below 0.1, then flatten and stay low and stable through 100,000 iterations, largely overlapping.}
    \label{fig:loss}
\end{figure}

We pretrained both models on 452 demonstrations on pre-collectd SO100 robot dataset for the same task , 
we then fine-tuned the output layers on 150 demonstrations on targeted SO101 robot. For ACT, we trained the policy as a conditional VAE with an action reconstruction objective (L1 on joint position targets) plus a KL regularizer on the latent, with temporal ensembling across overlapping chunks for smoothness~\cite{zhao2023-act}.
Our Diffusion Policy models action sequences via a conditional denoising diffusion process and is trained with the standard noise-prediction objective (mean-squared error L2 loss between predicted and sampled Gaussian noise), i.e., denoising score matching~\cite{chi2023diffusion}. Preprocessing consists of normalizing and batching action–observation pairs, and randomizing image brightness and contrast, to account for lighting variations during deployment.
Both policies were trained for 100,000 iterations using a learning rate of \(1 \times 10^{-5}\).

As shown in Figure~\ref{fig:loss}, both policies exhibited stable convergence, with training loss decreasing over iterations, suggesting successful learning of the demonstration task. All evaluations ran on a computer 
with an Intel Core i7 CPU, an NVIDIA RTX~5060 Ti GPU, and 16  GB of memory \cite{cyberpowerpc}. Both policies output 6-DoF joint positions.

\subsection{Procedure}


After being provided informed consent and agreeing to participate, experimenters described the medication-dispensing collaboration, the workspace layout, the prescription, and the safety stop procedure.
Each participant completed three trials per condition. Before each trial, the experimenter reset the trays, box, and bottle locations, announced the prescription, and started synchronized video recording. 
After each trial, participants took a one-minute break. The same workspace geometry, robot hardware, lighting, and camera setup were used across conditions.
The procedure was approved by the Institutional Review Board (IRB) at the authors' institution. Participants received USD \$6 Amazon gift cards based on the estimation of completion time of internal pilot studies, and the study took 29 minutes and 30 seconds on average.

\subsection{Measures}\label{subsec:measures}

All experiments were recorded at 30 frames per second (fps), from which, we extracted three dependent variables, task success, safety incidents, and completion time to test the hypotheses.
Regarding \textbf{task success}, a task was coded as successful if all prescribed items were sealed in the box and the box was delivered to the ready-to-order area. 
\textbf{Safety} was counted as safety-conflict events agreed by multiple raters. Specifically, raters coded simultaneous access to the same tray location and unintended physical contact between individuals.
\textbf{Completion time} is a continuous measure, coded from the frame in which the task is announced and the frame it was moved into the ready-to-order area. With the 30 fps frame rate, these frame indices were converted to timestamps in seconds.

\subsection{Data Analysis}
\label{subsec:data_analysis}

We analyzed our data in two steps: we tested all hypotheses with Bayesian repeated-measures ANOVA, and conducted a failure-taxonomy analysis of collaboration failures across conditions.

\subsubsection{Hypothesis Testing}

We used a Bayesian analysis framework \cite{Wagenmakers2018, vanDoorn2021}, which allows us to quantify evidence for and against competing hypotheses, including the null hypothesis ($H_0$). Unlike the Frequentist approach, which can only reject $H_0$ but cannot provide evidence in favor of $H_0$, the Bayesian method uses the Bayes Factor (BF) to compare the likelihood of data under two competing hypotheses: $H_1$ $(\bar{x}_1 \neq \bar{x}_2,\ \text{presence of an effect})$ and $H_0$ $(\bar{x}_1 = \bar{x}_2,\ \text{absence of an effect})$, e.g., $BF_{10}=7$ is that the data is seven times more likely to occur under $H_1$ than $H_0$, supporting $H_1$.

To better interpret BF values and facilitate decision-making, i.e., inconclusive or conclusive, we used the widely accepted discrete classification scheme \cite{Wagenmakers2018}. For evidence favoring $H_1$, $BF_{10}$ is deemed anecdotal (inconclusive) when $BF_{10}\in(1,3]$, moderate when $BF_{10}\in(3,10]$, strong when $BF_{10}\in(10,30]$, very strong when $BF_{10}\in(30,100]$, and extreme when $BF_{10}\in(100,\infty)$.
%
In the opposite case, for evidence favoring $H_0$ (i.e., against $H_1$), we use $BF_{\underline{01}}$ and the intervals are inverted: anecdotal (inconclusive) when $BF_{01}\in(1,3]$, moderate when $BF_{01}\in(3,10]$, strong when $BF_{01}\in(10,30]$, very strong when $BF_{01}\in(30,100]$, and extreme when $BF_{01}\in(100,\infty)$.

We also used a \textit{credible} interval (CI) instead of Frequentist’s confidence interval, a random interval that contains the estimated parameter of $\gamma$\% of the time. A credible interval provides a direct probability statement, i.e., $\alpha$\% probability that the parameter would fall in the interval.

With a within-subjects design,
we therefore used Bayesian repeated measures Analysis of Variance (RM-ANOVA) \cite{Wagenmakers2018}.
When there is a main effect or it cannot be ruled out (i.e., $BF_{10}\in[\frac{1}{3},3]$,
we conducted post hoc pairwise comparisons among conditions.

Another advantage of the Bayesian framework is the use of a flexible sample plan. Under the frequentist approach, one needs to conduct a power analysis to calculate sample size $N$ \cite{button2013power, bartlett2022have}. Experimenters then need to run $N$ participants and are not permitted to stop early or continue further on the basis of p-values without violating the underlying assumptions of frequentist statistical tests.
In contrast, the Bayesian approach is not grounded in the central limit theorem and does not require power analyses to determine $N$ \cite{correll2020avoid}. Instead, the experimenter is permitted (and indeed encouraged) to continue collecting data until enough evidence has been collected or resources have been exhausted.

\subsubsection{Video Coding and Codebook Development}\label{sec:video-coding}

We used an open, inductive video-coding procedure~\cite{corbin2015basics, saldana2016coding} to identify failures. Four raters independently coded each video frame by frame to mark the start and end frames with a failure label
as well as proposed a definition and noted example segments for later discussion.

To ensure a reliable coding scheme, all raters followed an iterative code-calibrate-refine loop to develop a codebook with high inter-rater reliability. First, all four raters independently coded a random sample of 50 videos (17\%) to develop a codebook that included the name, definition, and the failure start and end frames, as well as video examples. We then computed inter-rater agreement score, Krippendorff’s alpha~\cite{krippendorff2019}, and refined the codebook with another random 17\% of videos until the score reached \textit{0.8}~\cite{alpha}. Throughout the process, we reviewed disagreements, merged redundant labels, and clarified code definitions.


\textit{Use of Generative AI}: We used Claude Code to convert the raw video-coding data into the format required by JASP. The reformatted data were verified by the authors.

\section{Results}
\label{sec:results}

We report effects or lack of effects on effectiveness (H1), safety (H2), and efficiency (H3), and we analyze and categorize 95 video-coded collaboration failures to propose a taxonomy.

\subsection{Effectiveness, Efficiency, and Safety}
\label{sec:h3_result}


\begin{figure}
    \centering
    \includegraphics{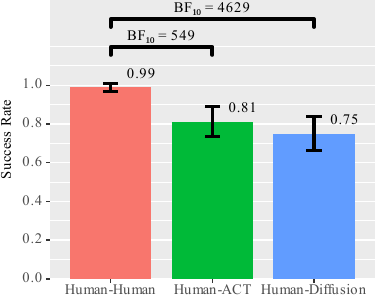}
    \caption{Mean success rate for collaboration effectiveness (HH: 0.99, ACT: 0.81, Diffusion: 0.75). Error bars show 95\% credible intervals. Results favor a difference between ACT and HH ($BF_{10}=549$) and Diffusion and HH ($BF_{10}=4629$).}
    \Description{Bar chart of mean collaboration success rate for the three conditions, with success rate from 0 to 1.0 on the vertical axis. Bars descend left to right: Human-Human near the top of the scale, Human-ACT lower, Human-Diffusion lowest. Each bar has an error bar for its 95\% credible interval, and two brackets above connect Human-Human to Human-ACT and to Human-Diffusion, each annotated with a Bayes factor.}
    \label{fig:effectiveness}
\end{figure}

\subsubsection{Effectiveness (H1 Supported).}
As shown in Figure~\ref{fig:effectiveness}, we found \textit{extreme evidence} ($BF_{10}=3.36\times10^{4}$) favoring an effect on task success. Post hoc comparisons revealed that Human-Human, achieving near-perfect success ($M=0.99$), outperformed both Human-ACT ($M=0.81$; $BF_{10}=549$, extreme evidence) and Human-Diffusion ($M=0.75$; $BF_{10}=4{,}629$, extreme evidence). Yet, there was only anecdotal evidence between Human-ACT and Human-Diffusion ($BF_{10}=2.795$). These results support H1: 
Visuomotor policies have lower success rates in human-robot collaborative tasks than those of human partners.



\subsubsection{Safety (H2 Inconclusive).}
Safety counts are low across all conditions, ranging from 0 to 4--HH: 0, ACT: 4, and Diffusion: 3.
RM-ANOVA revealed only anecdotal evidence favoring no difference among all conditions ($BF_{01}=1.75$), making H2 inconclusive.

\subsubsection{Efficiency (H3 Refuted; communication time).}

\begin{figure}
    \centering
    \includegraphics{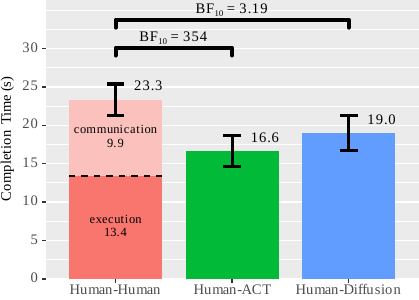}
    \caption{Mean completion time for collaboration efficiency (HH: 23.3s, ACT: 16.6s, Diffusion: 19.0s). Error bars show 95\% credible intervals. Results favor differences between ACT and HH ($BF_{10}=353.539$) and Diffusion and HH ($BF_{10}=3.187$).}
    \Description{Bar chart of mean collaboration completion time in seconds for the three conditions, with time from 0 to 30 on the vertical axis. Left to right, the bars are Human-Human (tallest), Human-ACT (shortest), and Human-Diffusion (intermediate). Each bar has an error bar for its 95\% credible interval, and two brackets above connect Human-Human to Human-ACT and to Human-Diffusion, each annotated with a Bayes factor.}
    \label{fig:efficiency}
\end{figure}

We found \textit{extreme evidence} ($BF_{10}=398.101$) for an effect on completion time. Surprisingly, post hoc pairwise comparisons revealed that robots in ACT and Diffusion complete the collaborative task faster than Human-Human, as seen in Figure \ref{fig:efficiency}, contrary to our hypothesis (H3) that Human-Human would be faster: extreme evidence ($BF_{10}=353.539$) that Human-ACT is $6.7$s faster than Human-Human ($M_{ACT}=16.6$s vs.\ $M_{HH}=23.3$s), moderate evidence ($BF_{10}=3.187$) that Human-Diffusion ($M_{Diff}=19.0$s) is $4.3$s faster than Human-Human, and anecdotal evidence ($BF_{01}=2.150$; $\Delta=2.4$s) for difference between Human-ACT and Human-Diffusion.

To better interpret Human-Human inefficiency, we conducted follow-up analyses:


First, we believe that excluding failed tasks may bias completion time comparisons. Thus, we computed task duration for all tasks, including not only successful tasks but also failed tasks, defined as the time from order announcement to task termination (successful delivery or experimenters stop after failure). It turned out that the effect remained extreme ($BF_{10}=395.889$; was 398.101). Pairwise comparisons again favored a difference between ACT/Diffusion and Human-Human (ACT vs. HH: $BF_{10}=353.539$; Diffusion vs. HH: $BF_{10}=3.187$), while there was only anecdotal evidence favoring no difference between ACT and Diffusion ($BF_{10}=0.465$). Thus, the refutation of H3 is not attributable to conditioning on success.


Second, from our observation during experiments, we believe Human-Human pairs were slower might be due to the communication time during collaboration. 
We thus removed communication time and computed pure execution time $T_{\text{exec}} = T_{\text{completion}} - T_{\text{comm}}$ (with $T_{\text{comm}}=0$ in the Human-ACT and Human-Diffusion conditions). 
We
annotated $T_{\text{comm}}$ from video by marking intervals of explicit coordination (e.g., gesture/pointing and other nonverbal turn-taking cues). We then reran Bayesian RM-ANOVA on execution time data, revealing very strong evidence favoring a difference in execution ($BF_{10}=39.765$).
Post hoc comparisons showed strong evidence ($BF_{10}=15.426$) that Human-Human executed 5.59s faster than Human-Diffusion ($M_{HH}=13.41$ vs.\ $M_{Diff}=19.0$), while the Human-Human vs.\ Human-ACT difference evidence was only anecdotal ($M_{ACT}=16.63$; $\Delta=3.22$; $BF_{10}=1.568$). Human-ACT and Human-Diffusion showed anecdotal evidence against a difference ($\Delta=2.37$; $BF_{01}=1.760$).
Thus, the human team slowdown was accounted for communication.



\subsection{Failure Analysis and Taxonomy}
\label{sec:failure-analysis}

\begin{figure}
    \centering
    \includegraphics[width=0.45\textwidth]{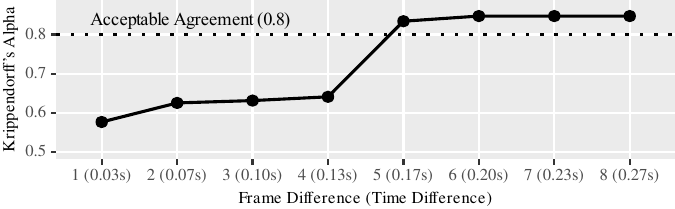}
    \caption{Krippendorff's $\alpha$ for inter-rater reliability in our video coding, reaching acceptable agreement (0.8) when frame difference increases to 5.}
    \Description{Line graph of inter-rater reliability versus frame-difference tolerance. The horizontal axis is frame difference from 1 frame (0.03 seconds) to 8 frames (0.27 seconds); the vertical axis is Krippendorff's alpha from about 0.5 to 0.8. A horizontal reference line marks the 0.8 acceptable-agreement threshold. The single line rises from about 0.55 at 1 frame, steps up around 4 to 5 frames, and reaches at about 0.8 from 5 frames (0.17 seconds) onward.}
    \label{fig:irr-curve}
\end{figure}

As ACT failed 19\% and Diffusion failed 25\% during the representative collaborative task, we conducted a failure analysis and derived a taxonomy out of 192 sessions: 32 participants $\times$ 2 conditions (ACT \& Diffusion) $\times$ 3 trials.
Regarding inter-rater reliability, Krippendorff’s \(\alpha\) passed 0.80 for acceptable agreement when the frame difference reached 5 frames (0.17 s), as shown in Figure~\ref{fig:irr-curve}.

After iterative coding, we identified 95 coordination failures and clustered them into a six-category taxonomy, with representative examples shown in Figure~\ref{fig:failures}.

\begin{enumerate}
    \item \emph{Passive Waiting} occurs when the human remains idle despite available non-overlapping work, inferring the robot's next subtask (Figure~\ref{fig:failures}a).
    It begins when idling starts and ends when the human initiates a task-relevant action. 
    \item \emph{Redundant Retrieval}: Both agents attempt to retrieve or have retrieved the same item. It is marked at the beginning of the duplicate retrieval attempt by the second agent (Figure~\ref{fig:failures}b), where both agents reach for, e.g., the same red bottle.
    \item \emph{Capability Miscalibration}: The human waits for, or delegates to, a robot action that the robot cannot or does not execute. For example, as shown in Figure~\ref{fig:failures}c, participants were expecting the robot to move or verify the patient box although it was the human's subtask as briefed at the beginning of the experiment.
    \item \emph{Task Model Uncertainty}: Human partner slows down 
    or mis-sequences actions due to being uncertain about the task state or the next step. For example, in Figure~\ref{fig:failures}d, participants retrieved the same-colored bottle even though it had been retrieved by the robot.
    \item \emph{Safety Avoidance}: The human halts or changes motion to avoid potential contact with the robot (e.g., withdrawing the hand; Figure~\ref{fig:failures}e).
    \item \emph{Safety Conflict}: Unintended physical contact between human and robot (Figure~\ref{fig:failures}f).
\end{enumerate}

\begin{figure}
    \centering
    \includegraphics{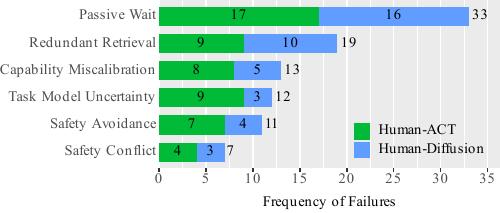}
    \caption{Distribution of failure categories.
    }
    \Description{Horizontal stacked bar chart of failure counts per category. Each bar's length is the number of failures (0 to 35 on the horizontal axis), split into a Human-ACT segment and a Human-Diffusion segment. Categories are ordered top to bottom by descending total: Passive Wait, Redundant Retrieval, Capability Miscalibration, Task Model Uncertainty, Safety Avoidance, and Safety Conflict. Per-category counts are given in the accompanying table.}
    \label{fig:failure_distribution}
\end{figure}


As illustrated in Figure \ref{fig:failure_distribution} on failure distribution, task allocation failures accounted for the largest share (54.7\%), with \emph{Passive Waiting} occurring most frequently (33; 34.7\%), followed by \emph{Redundant Retrieval} (19; 20\%). In both cases, when the robot’s next subtask was unclear, participants either waited for the robot's action to become apparent (Passive Waiting) or acted in parallel and sometimes duplicated the robot’s retrieval (Redundant Retrieval).
Unclear mental model failures were also substantial, including \emph{Task Model Uncertainty} (12; 12.6\%) and \emph{Capability Miscalibration} (13; 13.7\%), in which participants did not have a clear understanding of the robot's capabilities or task's current and next steps.
Safety failures were least frequent, consisting of \emph{Safety Avoidance} (11; 11.6\%) and \emph{Safety Conflict} (7 failures; 7.4\%).


\begin{figure}
    \centering
    \includegraphics[width=1\columnwidth]{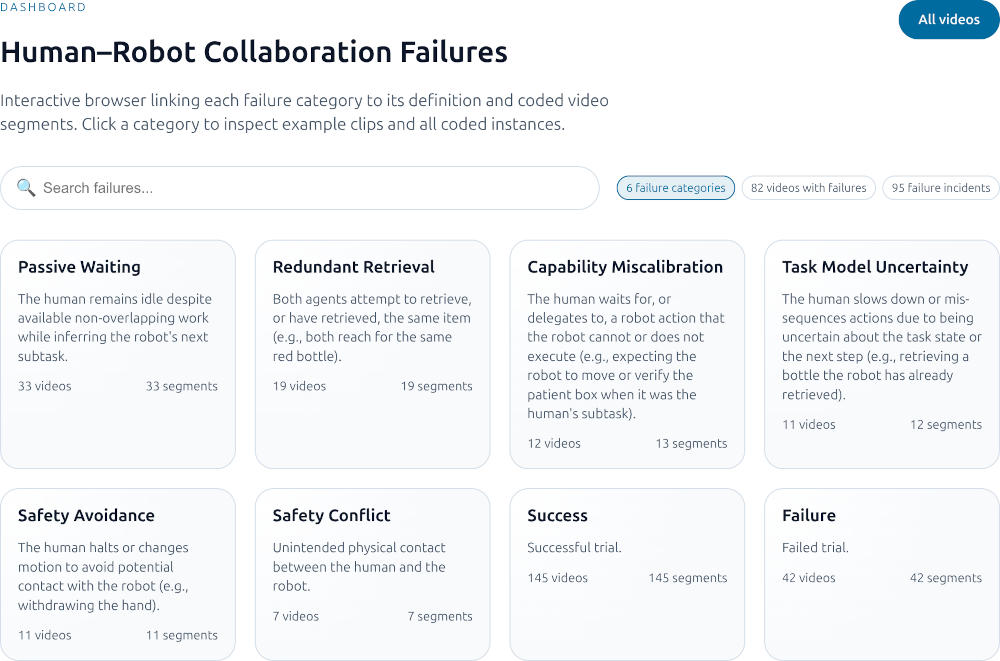}
    \caption{The interactive codebook visualization website (\url{https://huggingface.co/spaces/therarelab/hrc-failures}) to explore the codebook and the taxonomy as well as successful and failed tasks.
    }
    \Description{Two stacked screenshots of the interactive codebook web tool; the link is in the caption. Top, the home page: a search box above a grid of cards, one per code (Success, Failure, Safety Conflict, Safety Avoidance, Passive Wait, Redundant Retrieval, Task Model Uncertainty, Capability Miscalibration), each showing a short definition and its video and segment counts. Bottom, the Redundant Retrieval category page: a representative coded video clip with a caption, above a scrollable list of all coded instances with file names, frame ranges, and thumbnail links.}
    \label{fig:viz}
\end{figure}

To support accessibility of the taxonomy and codebook, 
we developed a visualization website (Figure \ref{fig:viz}; \url{https://huggingface.co/spaces/therarelab/hrc-failures}) 
that links each failure category to its definition in the finalized codebook and representative coded video segments. 
The tool takes as input the finalized codebook (category names and definitions) and the coded annotations (video IDs with start and end frames) and provides an interactive category browser in which each coded instance links to the corresponding clip, enabling inspection of all coded failures.

\section{Discussion}
\label{sec:discussion}

\subsection{H1: Collaboration Effectiveness Must Consider Communication}
Compared to the human-human condition, both the state-of-the-art ACT and Diffusion policies underperform in collaboration, confirming H1.
Sharing mostly similar failures in our collaborative kitting task, the architectural differences in action generation between ACT and Diffusion mattered less. Rather, from the six categories of the failures in our proposed taxonomy, a key limitation that both policies shared emerges: Neither of them signaled their next action or task intention to the human partner while the two humans spent time communicating, which eventually increased effectiveness. This suggests that evaluating visuomotor policies solely on autonomous task success overlooks failures that emerge when the policy collaborates with a human partner. Additionally, instead of collecting training data solely from the workspace, human collaborators' data on communication, either implicit motion or explicit verbal ones, might be beneficial. 


\subsection{H3: Efficiency Alone is Not Sufficient for Collaboration, Calling for Communication}

Contrary to our hypothesis three (H3) that visuomotor policies would take longer to complete collaborative tasks than human partners, they actually completed the collaboration faster than the human partner. However, our follow-up analysis revealed that
human partners executed faster than visuomotor policies when communication time was subtracted. Moreover, coded failures were far less frequent in the human-human condition, with only two passive waiting and a single task model uncertain failures. These findings suggest that human partners spend additional time on explicit coordination through communication, preventing downstream breakdowns that would fail the whole collaboration.
Thus, to evaluate visuomotor policies in collaborations, the efficiency metric of task completion should be accompanied by 
communication time that helps achieve eventual collaboration success. 
Similarly, communication data can also be collected and learned.

\subsection{Collaboration Failure
Taxonomy: Task Allocation Failures}
Among all collaboration failures identified in the taxonomy, Passive Waiting and Redundant Retrieval, those task allocation failures among collaborators were the most frequent and accounted for over half of all failures (52/95=54.7\%) in
both ACT and Diffusion Policy, reflecting their incapabilities
of implicit task allocation for effective collaboration.
Some participants echoed this directly in their free responses. P12 said: \textit{``I always need to wait until it chooses a bottle first, otherwise we may choose the same one''}. P5 said \textit{``when working with a human, I know what he is thinking about... but when working with a robot, I need to predict which one it is picking''}. 

\textbf{Potential Design Priority 1:}
Another participant, P19, attempted to give a potential solution, saying%
: \textit{``Maybe if something is implemented that indicates which box it's going for, it would feel the same''}.
With this, to reduce those task allocation failures like passive waiting and redundant actions, visuomotor policies, or systems accompanying them, may need to anticipate and communicate high-level intent 
of the next subtask.
Implementation options may include: (a) lightweight intent predictors or world-prediction models~\cite{ali2025world} that forecast near-term task evolution (e.g., intended target/trajectory, next subtask, and likely partner response) from current context and recent interaction history; and (b) an intent communication layer that renders these forecasts as short previews (e.g., subtask tags or brief natural-language cues) delivered via speech or visual overlays with projector-based augmented reality.



\subsection{Collaboration Failure
Taxonomy: Mental Model Failures}
Unclear mental model failures, i.e., Task Model Uncertainty and Capability Miscalibration failures, accounted for a quarter  (25/95=26.3\%) of all failures
with the state-of-the-art visuomotor policies. 
As the names suggest, these failures reflect miscalibration and uncertainty about the robot's role, capabilities, and overall task structure. With human partners, such expectations are continually updated through mutual signaling or communication. However, with visuomotor policies that do not communicate, humans can only infer from robot motions, leading to persistent miscalibration and uncertainty about how the collaboration will continue. Those failure categories align with HRI work on shared mental models, in which team performance depends on partners maintaining aligned expectations about the task state, roles, and future actions~\cite{Nikolaidis2017MutualAdaptation}. 

\textbf{Potential Design Priority 2:} To clarify the humans' mental model of robots controlled by these visuomotor policies, robots can continuously calibrate human expectations by (i) explicitly communicating their capabilities and limits, i.e., what the robot can and cannot do, (ii) maintaining and signaling learned skill capabilities using confidence and out-of-distribution detection, e.g., when the robot may fail or require assistance, and (iii) providing guidance when interaction behavior indicates miscalibration.

\textbf{Potential Design Priority 3:} 
When human action changes the state distribution, the policies should be capable of handling interruptions and replans to enable recovery.
Implementation options may include: (a) an explicit interrupt interface that allows rapid human takeover or goal redirection during ambiguous states; and (b) replanning that conditions on the human’s inferred next action rather than replaying long open-loop chunks.

\section{General Limitations and Future Work}
As seen from the results and priorities, generative visiomotor models needs to be improved for collaborative performance. Yet, we acknowledge a number of limitations.

First, although we selected a representative task domain characterizing coordination in a shared physical workspace,
subtask allocation, and task sequencing, other tasks or setups, including robot platforms, may induce additional and different failures: for example, longer-horizon tasks with mobile manipulators, partially observable settings like multi-room environments, and physical human-robot interactions like handover or collaborative transport. All these may warrant future work.

Second, the human-human condition has inherent asymmetry in that they communicate verbally, compared to other conditions. Once the Potential Design Priority 1 is achieved and robots with generative visuomotor models are capable of communicating high-level intent of the next subtasks with generative visuomotor models, future human-subjects studies can bring new insights.

\section{Conclusion}
In this work, we conducted a human-subjects study to examine the performance of state-of-the-art visuomotor policies in a representative human-robot collaboration task and introduced a failure taxonomy following a systematic analysis of collaboration failures that arise when humans collaborate with such policies. Specifically, in a 32-participant within-subjects study of a medication-dispensing collaborative kitting task, we found that current learned policies underperformed compared to human teammates. First, Human-ACT and Human-Diffusion teams achieved substantially lower collaboration success than Human-Human teams.
Second, grounded video analysis yielded a six-category taxonomy of collaboration failures, spanning task allocation failures (i.e., Passive Waiting, Redundant Retrieval), mental model failures (i.e., Task Model Uncertainty, Capability Miscalibration), and safety-related failures (i.e., Safety Avoidance, Safety Conflict).
Overall, our results show that generative visuomotor policies underperform relative to human teammates.
With the insights from this study and proposed potential design priorities, we hope the human-robot collaboration and human-centered robot learning communities will be inspired to continue improving towards more effective, efficient, and safe human-robot collaboration.


\begin{acks}
This work has been supported in part by the U.S. National Science Foundation (2529206).
\end{acks}

\bibliographystyle{ACM-Reference-Format}
\balance
\bibliography{references}

\end{document}